\pdfoutput=1
\documentclass[10pt,logo,copyright]{nvidiatechreport}
\usepackage[authoryear,sort&compress,round]{natbib}

\usepackage[utf8]{inputenc} 
\usepackage[T1]{fontenc}    

\usepackage{parskip}        
\usepackage{url}            
\usepackage{hyperref}       
\usepackage{booktabs}       
\usepackage{amsfonts}       
\usepackage{nicefrac}       
\usepackage{microtype}      
\usepackage{xcolor}         
\usepackage[dvipsnames]{xcolor} 
\usepackage{graphicx}
\usepackage{animate}        
\usepackage{subcaption}
\usepackage{tabularx}
\usepackage{makecell}
\usepackage{adjustbox}
\usepackage{setspace}
\newcolumntype{M}[1]{>{\centering\arraybackslash}m{#1}}
\usepackage{float}
\usepackage{tikz}
\usetikzlibrary{positioning,shapes,arrows}
\usepackage{amsmath,amsfonts,bm, bbm,leftindex}
\usepackage{multirow}
\usepackage{comment}
\usepackage{gensymb}
\usepackage{lipsum}
\usetikzlibrary{arrows.meta, positioning, fit}
\usepackage[para]{threeparttable}
\usepackage{tikz}
\usetikzlibrary{tikzmark}

\usepackage{placeins}      

\def\eqref#1{equation~\ref{#1}}

\def\1{\bm{1}}

\DeclareMathAlphabet{\mathsfit}{\encodingdefault}{\sfdefault}{m}{sl}
\SetMathAlphabet{\mathsfit}{bold}{\encodingdefault}{\sfdefault}{bx}{n}

\makeatletter
\let\save@mathaccent\mathaccent
\newcommand*\if@single[3]{%
  \setbox0\hbox{${\mathaccent"0362{#1}}^H$}%
  \setbox2\hbox{${\mathaccent"0362{\kern0pt#1}}^H$}%
  \ifdim\ht0=\ht2 #3\else #2\fi
  }
\newcommand*\rel@kern[1]{\kern#1\dimexpr\macc@kerna}
\newcommand*\widebar[1]{\@ifnextchar^{{\wide@bar{#1}{0}}}{\wide@bar{#1}{1}}}
\newcommand*\wide@bar[2]{\if@single{#1}{\wide@bar@{#1}{#2}{1}}{\wide@bar@{#1}{#2}{2}}}
\newcommand*\wide@bar@[3]{%
  \begingroup
  \def\mathaccent##1##2{%
    \let\mathaccent\save@mathaccent
    \if#32 \let\macc@nucleus\first@char \fi
    \setbox\z@\hbox{$\macc@style{\macc@nucleus}_{}$}%
    \setbox\tw@\hbox{$\macc@style{\macc@nucleus}{}_{}$}%
    \dimen@\wd\tw@
    \advance\dimen@-\wd\z@
    \divide\dimen@ 3
    \@tempdima\wd\tw@
    \advance\@tempdima-\scriptspace
    \divide\@tempdima 10
    \advance\dimen@-\@tempdima
    \ifdim\dimen@>\z@ \dimen@0pt\fi
    \rel@kern{0.6}\kern-\dimen@
    \if#31
      \overline{\rel@kern{-0.6}\kern\dimen@\macc@nucleus\rel@kern{0.4}\kern\dimen@}%
      \advance\dimen@0.4\dimexpr\macc@kerna
      \let\final@kern#2%
      \ifdim\dimen@<\z@ \let\final@kern1\fi
      \if\final@kern1 \kern-\dimen@\fi
    \else
      \overline{\rel@kern{-0.6}\kern\dimen@#1}%
    \fi
  }%
  \macc@depth\@ne
  \let\math@bgroup\@empty \let\math@egroup\macc@set@skewchar
  \mathsurround\z@ \frozen@everymath{\mathgroup\macc@group\relax}%
  \macc@set@skewchar\relax
  \let\mathaccentV\macc@nested@a
  \if#31
    \macc@nested@a\relax111{#1}%
  \else
    \def\gobble@till@marker##1\endmarker{}%
    \futurelet\first@char\gobble@till@marker#1\endmarker
    \ifcat\noexpand\first@char A\else
      \def\first@char{}%
    \fi
    \macc@nested@a\relax111{\first@char}%
  \fi
  \endgroup
}
\makeatother

\setcitestyle{numbers,square}

\newcommand{\modelname}{SAM-FoundationX}
\newcommand{\ours}[0]{\modelname{}\xspace}

\definecolor{darkred}{rgb}{0.7, 0.0, 0.0}

\DeclareUnicodeCharacter{2212}{\ensuremath{-}}   
\DeclareUnicodeCharacter{2192}{\ensuremath{\rightarrow}}
\DeclareUnicodeCharacter{00B0}{\textdegree}

\usepackage{pifont}
\usepackage{wrapfig}
\usepackage{longtable}

\usepackage[nameinlink]{cleveref}
\crefname{equation}{Eq.}{Eqs.}
\crefname{figure}{Fig.}{Figs.}
\crefname{section}{Sec.}{Sec.}
\crefname{appendix}{App.}{App.}
\crefname{table}{Tab.}{Tabs.}
\crefname{algorithm}{Algo}{Algo}
\crefname{thm}{Thm}{Thm}
\Crefname{thm}{Thm}{Thm}
\crefname{prop}{Prop}{Prop}

\newcommand{\crefnames}[3]{%
  \@for\next:=#1\do{%
    \expandafter\crefname\expandafter{\next}{#2}{#3}%
  }%
}

\title{\modelname{}: An Open-Source, End-to-End Perception Pipeline for
Millimetre-Accurate Zero-Shot 6-DoF Pose Estimation}

\author[1,*]{Zheng Wang}
\author[1,*]{Yizhou Zhao}
\author[1]{Bowen Wen}
\author[1]{Wind Yuan}
\author[1]{Nishant Sharma}
\author[1]{Louise Huang}
\author[2]{Gabriel~James~Goenawan}
\author[2]{Zi~Jian~Yew}
\author[2]{Felix~Neumann}
\author[2]{Anton~Boykov}
\affil[1]{NVIDIA, Santa Clara, CA, USA}
\affil[2]{Intrinsic}


\begin{abstract}
Robotic manipulation requires accurate object localization in workcells whose part catalogues,
camera configurations, and visual conditions can change. We present SAM-FoundationX, an
open-source perception pipeline for CAD-based 6-DoF object pose estimation that combines
pretrained segmentation, stereo, and pose models without target-object neural-network
fine-tuning. SAM~3 generates text-prompted instance proposals, and FoundationPose registers
each candidate against its object model. For calibrated multi-view RGB input, FoundationStereo
provides metric depth through feasibility-aware stereo-pair selection; measured depth can be
used when available. Geometric feedback connects these stages through optional CAD-guided
re-segmentation, render-based candidate ranking, and cross-view pose consolidation.
Dataset-specific configurations expose the sensing and selection choices needed for deployment
while keeping the pretrained networks fixed. We evaluate the pipeline on selected BOP datasets,
covering household-object manipulation and industrial part localization. We then demonstrate
the pipeline on a real AgileX Piper arm in a camera-calibration and pick-and-place workflow.
The study examines how component integration, calibration, and proposal
selection influence application-relevant perception, and discusses the requirements for
connecting the resulting poses to a robotic manipulation system.
\end{abstract}

\begin{document}

\maketitle

\begingroup
\renewcommand{\thefootnote}{\fnsymbol{footnote}}
\footnotetext[1]{Zheng Wang and Yizhou Zhao contributed equally to this research.}
\endgroup

{\abscontent\par}

\begin{figure}[t]
\centering
\includegraphics[width=\textwidth,height=0.28\textheight,keepaspectratio]{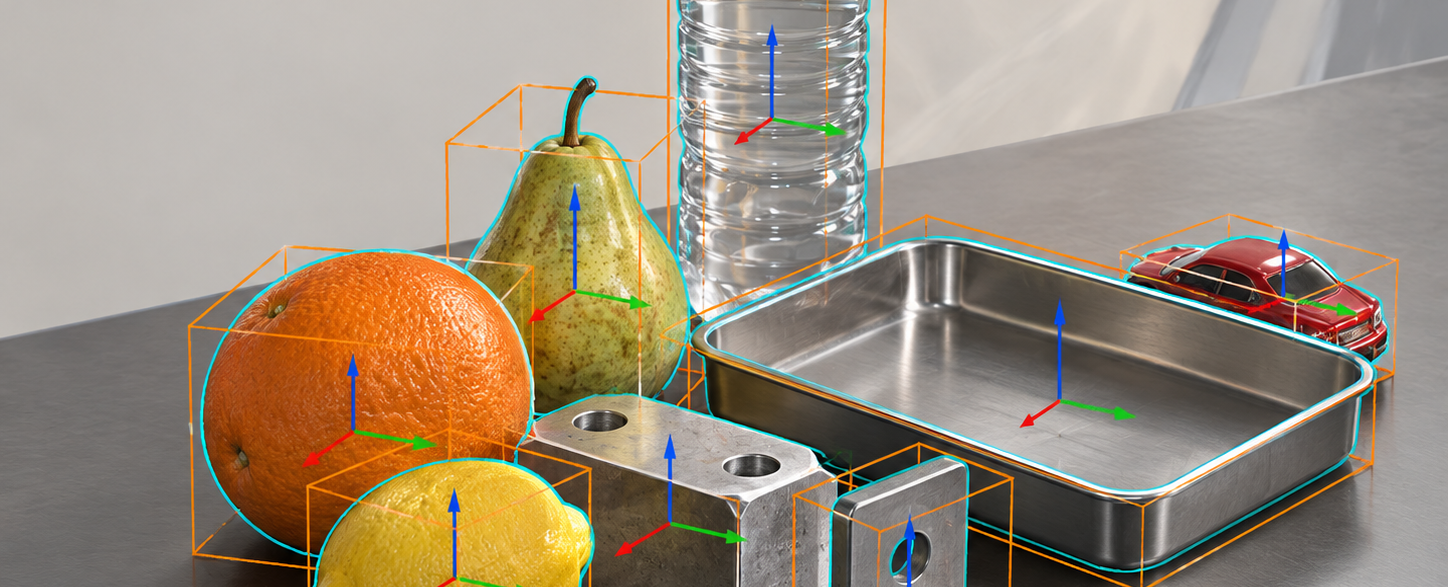}
\caption{\textbf{Occlusion-aware multi-object pose estimation.} A staged tabletop illustration of the pipeline target setting: multiple objects mutually occlude one another while the system predicts an instance mask (cyan) and a 6-DoF CAD pose frame (orange) for each visible object.}
\label{fig:occlusion-teaser}
\end{figure}

\section{Introduction}
\label{sec:intro}
Robotic bin picking, machine tending, and object placement require a perception system to
identify parts and estimate their positions and orientations in a coordinate frame shared with
the robot. In applications with changing part catalogues, collecting annotated images and
training a separate model for each new object can impose a substantial integration cost.
Manufacturing workflows often provide CAD geometry, making model-based localization a practical
interface between perception and task planning. The application challenge is to use that geometry
with available sensors while controlling the errors and failure modes that affect manipulation.

Generalizable pose estimators such as MegaPose, FoundPose, and
FoundationPose~\citep{labbe2023megapose,ornek2024foundpose,wen2024foundationpose} reduce the need
for object-specific network training. Their deployment nevertheless requires object localization,
consistent camera geometry, and suitable depth or image evidence. A missed instance cannot be
recovered by refining an unrelated pose, and an inaccurate mask or depth map can compromise
registration. These dependencies motivate studying the composition of perception components as
an application-level problem.

Sensor choice introduces a second integration challenge. A workcell may offer calibrated RGB
views, an RGB-D camera, or both. Stereo matching provides a route from RGB images to metric
geometry, but its usefulness depends on camera calibration, image overlap, working distance,
and the disparity range of the model. Supplying more widely separated views does not necessarily
improve the depth estimate. FoundationStereo~\citep{wen2025foundationstereo} makes transferable
stereo prediction available, while the selection and geometric preparation of its inputs remain
system responsibilities.

The evaluation must also reflect the intended task. Object detection coverage, pose accuracy,
and successful manipulation measure different outcomes. Rotation errors can displace grasp
contacts or remote object surfaces even when the estimated object centre is accurate. We
therefore consider detection quality and surface-based pose errors alongside the BOP evaluation
protocols~\citep{hodan2020bop,bopTasks}. These measurements characterize the perception stage;
robot execution additionally depends on camera-to-robot calibration, grasp selection, and motion
planning.

SAM-FoundationX integrates SAM~3~\citep{carion2026sam3}, FoundationStereo, and FoundationPose
with explicit geometric interfaces. Text prompts generate candidate masks, stereo or measured
depth supplies metric geometry, and CAD registration yields object poses. Optional feedback
uses a pose-rendered CAD box to obtain a revised mask, followed by another registration pass.
Candidate scoring and, when configured, cross-view pose consolidation provide further selection.
The pretrained network weights remain fixed. Prompt selection and geometric scoring parameters
are configurable, and their use of development annotations is disclosed separately from network
training.

\subsection{Contributions}
This work makes three contributions:
\begin{itemize}
  \item An open-source, configurable perception pipeline that connects text-prompted instance
  segmentation, metric depth, and CAD-based pose estimation for changing object catalogues.
  Calibrated RGB and measured-depth inputs share the downstream registration interface.
  \item Geometric integration mechanisms comprising stereo-pair feasibility checks,
  pose-guided re-segmentation, and candidate selection, with optional cross-view consolidation.
  The method specifies the inputs and assumptions required by each mechanism.
  \item Evaluation on HOPE, HOPEv2, T-LESS, XYZ-IBD, IPD, HB, YCB-V, and LM-O, together with an analysis of
  configuration sensitivity and the calibration, confidence, and coordinate-frame requirements
  for robotic integration.
\end{itemize}

The following sections review related approaches, describe the pipeline, and present the
evaluation protocol and available quantitative results. We then demonstrate robotic integration
through camera calibration and pick-and-place execution.

\section{Related Work}
\label{sec:related}

\paragraph{Generalizable pose estimation with CAD models.}
Recent methods reduce the cost of introducing a new object by reusing representations learned
across objects. MegaPose~\citep{labbe2023megapose} learns pose hypothesis generation and refinement
from large-scale synthetic data, using rendered views of a supplied CAD model to estimate the pose
of an unseen object. FoundPose~\citep{ornek2024foundpose} uses frozen foundation-model features to
establish image-to-model correspondences and refine pose through feature alignment, without
pose-specific network training. FoundationPose~\citep{wen2024foundationpose} provides reusable
pose refinement and hypothesis scoring for novel objects, supporting both CAD models and
representations reconstructed from reference images. We adopt FoundationPose in its CAD-based
mode and study how stereo depth,
instance proposals, and feedback from rendered geometry affect the assembled pipeline. Here,
\emph{zero-shot} refers to keeping pretrained network weights fixed for target objects. Camera
calibration, CAD preparation, prompt selection, and the development-data use described
in Sec.~\ref{sec:results} remain separate requirements.

\paragraph{Pose estimation from object reference views.}
An alternative to supplying CAD geometry is to acquire reference images of each object.
OnePose~\citep{sun2022onepose} reconstructs an object from a short RGB scan and matches image
features to its structure-from-motion model. OnePose++~\citep{he2022oneposepp} extends this approach
with detector-free matching and a semi-dense reconstruction to address objects with limited texture.
Gen6D~\citep{liu2022gen6d} uses posed reference images for detection, viewpoint selection, and
pose refinement. GS-Pose~\citep{cai2025gspose} builds object representations from posed RGB images,
including a Gaussian-splatting model used for render-and-compare refinement. These approaches
reduce dependence on CAD assets while retaining an object acquisition or reconstruction stage;
fitting an object representation is distinct from retraining a generalizable pose network.
Their reference views describe the object before deployment, whereas our calibrated views observe
the scene being localized. Our setting assumes an available CAD model and therefore avoids a
reference-image acquisition stage.

\paragraph{Multi-view and stereo object pose estimation.}
Multiple scene views provide geometric constraints for resolving depth and appearance ambiguity.
CosyPose~\citep{labbe2020cosypose} consolidates single-view hypotheses for known objects and jointly
refines camera and object poses through object-level bundle adjustment.
EpiSurfEmb~\citep{haugaard2023episurfemb} combines learned object-surface correspondence
distributions with epipolar geometry to sample 3D correspondences across views.
KeyPose~\citep{liu2020keypose} demonstrates stereo-based 3D keypoint estimation for transparent
objects using supervised instance and category models. CosyPose and EpiSurfEmb rely on learned
components for their target object sets, while KeyPose's category models generalize within
categories represented during training.
AlignPose~\citep{mikestikova2026alignpose} is especially close to our setting: it uses CAD models,
calibrated RGB views, and frozen visual features, aggregating initial pose candidates and jointly
optimizing their agreement with rendered features across cameras. It already demonstrates
multi-view pose estimation without target-object neural training. Our stereo path uses the
additional views to recover metric depth for FoundationPose. An optional cross-view stage
consolidates pose estimates using their induced CAD projections, as described in
Sec.~\ref{sec:stage4}. AlignPose directly optimizes a shared object pose against multi-view
image features. These approaches use different observations for refinement; a controlled
comparison must account for initialization, view count, and detection inputs.

\paragraph{Promptable segmentation and geometric feedback.}
Segment Anything~\citep{kirillov2023sam} makes promptable segmentation transferable across image
domains. CNOS~\citep{nguyen2023cnos} applies segmentation proposals and frozen visual features to
novel CAD objects, matching proposed regions against rendered templates.
SAM-6D~\citep{lin2024sam6d} combines proposal selection with a generalizable pose estimator for
novel objects in RGB-D images. These works are direct precedents for composing segmentation and
pose estimation. SAM~3~\citep{carion2026sam3} further supports concept prompts, including short
noun phrases, to detect and segment matching instances. In our pipeline, such prompts provide
candidate regions, while CAD-render agreement supplies evidence for selecting geometrically
consistent hypotheses. Rendering as a refinement signal also has a substantial history:
DeepIM~\citep{li2018deepim} iteratively corrects pose by comparing rendered and observed images,
and both MegaPose and FoundationPose build on render-and-compare estimation. Our particular
coupling uses an estimated pose to derive a CAD bounding-box prompt for a second segmentation
pass, reruns pose estimation, and ranks candidates using mask and box agreement. This extends
the role of rendered geometry to revising the segmenter's input prompts as well as assessing pose.

\paragraph{Foundation models for scene geometry.}
Depth Anything~V2~\citep{yang2024depthanythingv2} provides transferable monocular depth features
and predictions, while DUSt3R~\citep{wang2024dust3r} and VGGT~\citep{wang2025vggt} infer scene
geometry from image collections with reduced dependence on supplied camera parameters. Such
representations address broader reconstruction tasks; registering a particular CAD object in
metric coordinates additionally requires object association and pose estimation.
FoundationStereo~\citep{wen2025foundationstereo} targets stereo matching with strong
cross-domain generalization. We use its predicted disparity together with known camera
calibration to recover depth in physical units. This choice makes stereo-pair feasibility and
rectification explicit parts of the pipeline, and allows the resulting depth to feed an existing
RGB-D pose estimator. Our focus is how the connections between pretrained segmentation,
stereo, and pose models affect end-to-end object localization when the underlying networks
remain fixed.

\section{Method}
\label{sec:method}
\subsection{Problem formulation and assumptions}
\label{sec:io}
\begin{figure*}[t]
\centering
\includegraphics[width=\textwidth]{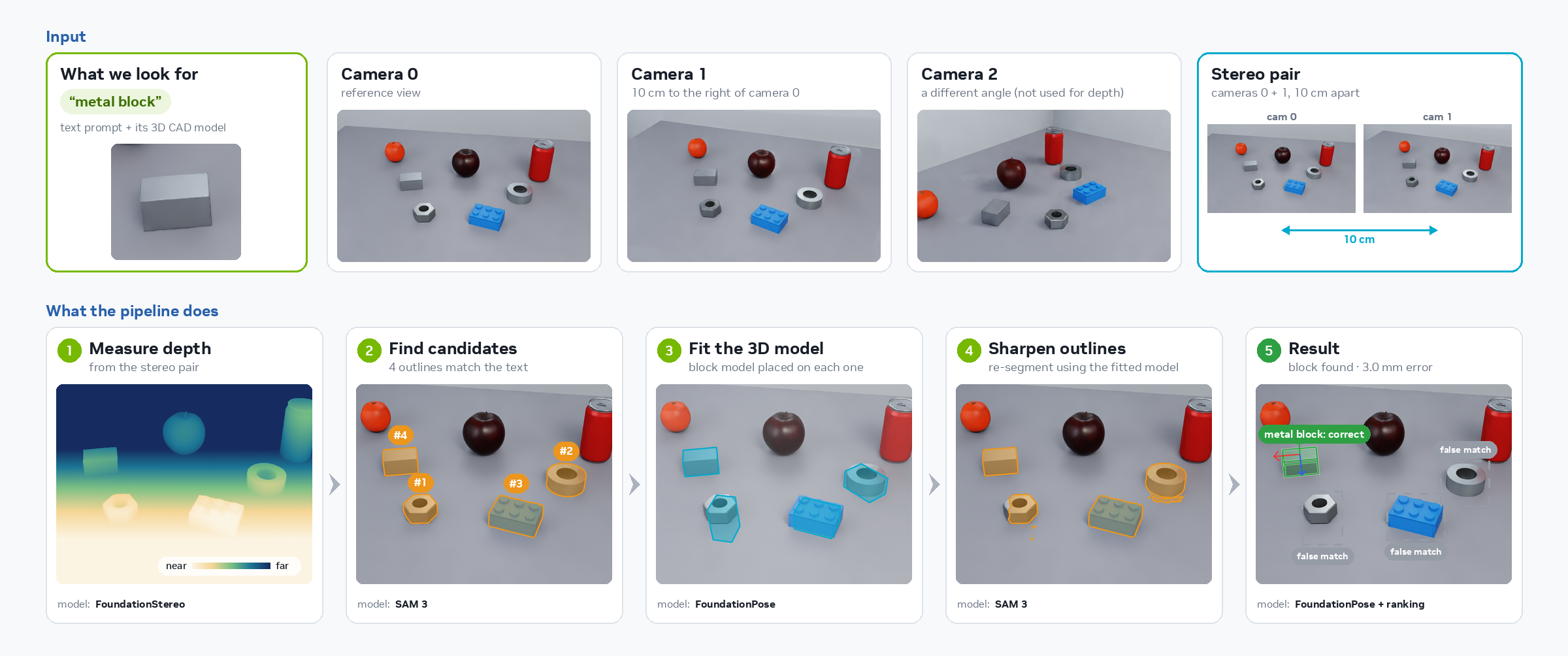}
\caption{\textbf{From camera images to a 6D object pose on a tabletop stage.} The pipeline
accepts calibrated multi-view RGB, a stereo pair, or RGB-D input; this example uses a stereo pair.
\emph{Input:} the target is specified by the text prompt ``metal block'' and its CAD model; three
cameras view the stage, and cameras~0 and~1, 10\,cm apart, form the stereo pair.
\emph{Pipeline:} (1)~FoundationStereo computes depth from the stereo pair (with an RGB-D camera,
the measured depth is used instead); (2)~SAM~3 proposes four candidate outlines matching the
prompt; (3)~FoundationPose fits the block's CAD model to each candidate; (4)~the fitted model
guides SAM~3 to re-segment each candidate; (5)~after a second fit and ranking, the metal block is
recovered with a 3.0\,mm maximum-vertex error. In this run three look-alike metal parts also pass
the ranking (grey, false matches). All panels are recorded outputs of a single run.}
\label{fig:pipeline}
\end{figure*}

For each target class $o$, the pipeline receives a CAD mesh $\mathcal{M}_o$ and a short text
prompt $p_o$. The stereo input is a set of images of a static scene with known camera intrinsics
and relative extrinsics. Alternatively, a single image and an aligned measured-depth map can
be supplied. The output is a set of instance hypotheses
\begin{equation}
  \mathcal{H}=\{(o_i,M_i,T_{CO,i},s_i)\}_{i=1}^{N},
\end{equation}
where $M_i$ is an instance mask, $T_{CO,i}\in SE(3)$ maps object coordinates into a designated
reference camera, and $s_i$ is a ranking score. The pose comprises rotation $R_i$ and translation
$t_i$. CAD geometry, depth, and translation must use consistent physical units. Multiple
hypotheses may share an object class. Figure~\ref{fig:pipeline} summarizes the processing stages.

The method assumes rigid objects and sufficiently accurate CAD geometry. Stereo additionally
requires a static scene over the selected views, overlapping fields of view, and usable
calibration. Static geometry permits correspondence across frames but does not ensure that every
camera pair is suitable. An approximate working-distance interval is used to screen candidate
pairs. These requirements also apply when a moving camera captures a stationary scene.

\subsection{Metric depth and stereo-pair selection}
\label{sec:stage1}
For a reference image, candidate partner views are assessed using rectification rotation and
disparity feasibility over the working volume. The selected pair is rectified and processed by
FoundationStereo~\citep{wen2025foundationstereo}. In a rectified pair with aligned principal
points, depth satisfies
\begin{equation}
  Z(u)=\frac{f_x b}{d(u)},
  \label{eq:stereo}
\end{equation}
where $b$ is the baseline in physical units, $f_x$ is the rectified focal length in pixels,
and $d(u)$ is disparity. The implementation uses the rectified camera model and reverses any
applied disparity pre-shift before reconstructing points in the reference camera frame.
Image resizing and rectification must be reflected in the camera parameters.

The interval $[Z_{\min},Z_{\max}]$ induces an expected disparity interval, which is checked
against the backend's supported search range. The working interval also informs disparity
pre-shifting when needed. Pair selection and pre-shifting are separate operations: specifying
the interval can change the selected partner even when no shift is required. With measured
depth, this stage instead loads the aligned map and applies its declared depth scale.

\subsection{Text-prompted instance proposals}
\label{sec:stage2}
SAM~3~\citep{carion2026sam3} processes the reference image with each class prompt and generates
candidate masks and confidence scores. The scene representation is initialized at the depth
map's image resolution so that masks and depth are spatially compatible; depth values are not
inputs to SAM~3. A confidence threshold controls proposal generation, with 0.2 used in the
baseline configuration.

Prompts can describe visible shape, colour, or package form. Similar objects may share a useful
prompt, so the proposal stage need not uniquely determine CAD identity. Registration and ranking
then assess each candidate against its requested object model. Prompt selection is part of the
configuration protocol, and any use of annotated development data must be distinguished from
inference on an unlabelled image.

\subsection{Pose registration and optional mask refinement}
\label{sec:stage3}
FoundationPose~\citep{wen2024foundationpose} estimates a pose from the image, candidate mask,
depth map, and CAD mesh. Its internal pose refinement remains part of registration. A separate,
optional feedback pass renders the CAD model at this estimate and measures silhouette agreement,
\begin{equation}
  a_i=\operatorname{IoU}\!\left(M_i,\mathcal{R}_{\mathrm{mask}}(\mathcal{M}_{o_i},T_{CO,i})\right).
\end{equation}
When $a_i$ lies in a configured intermediate band, the rendered CAD bounding box is passed to
SAM~3 as a spatial prompt. The resulting mask replaces the original proposal, the mask set is
deduplicated, and FoundationPose is run again. The baseline band is $[0.2,0.8]$, with mask
non-maximum suppression (NMS) at IoU 0.6.

This gate targets proposals whose initial geometry may be informative enough to improve the
mask. High agreement provides less reason to replace it, while low agreement can indicate an
incorrect class or pose. The gate is a heuristic; neither silhouette overlap nor a second pass
guarantees a correct instance assignment.

\subsection{Candidate ranking and multi-view consolidation}
\label{sec:stage4}
A configurable score combines segmentation confidence, rendered mask and box agreement, and
the FoundationPose score:
\begin{equation}
  s_i=w_s c_i+w_m a_i+w_b b_i-\frac{q_i}{\alpha},
  \qquad \text{retain if }s_i\geq\tau.
  \label{eq:ranking}
\end{equation}
Here $c_i$ is SAM~3 confidence, $a_i$ and $b_i$ are mask and bounding-box IoU with the rendered
CAD projection, and $q_i$ is the score returned by the configured pose backend. Its sign and
scale follow that backend's convention. The same coefficients are applied across classes
within a profile. The baseline uses $(w_s,w_m,w_b,\alpha)=(2,4,1,100)$ and cutoff 4.194;
the T-LESS profile uses $(-1.93,4,5.95,18.03)$ and cutoff 6.0. These are configured or fitted
operating points, not universal constants or calibrated probabilities. The HOPE and XYZ-IBD
sensor-depth profiles instead rank using the FoundationPose term.

For multi-view detection, an optional postprocessing stage transforms per-view hypotheses to
a common camera frame and associates same-class candidates using CAD symmetry and geometric
proximity. The IPD configuration fits a common rigid pose to CAD projections induced by the
per-view pose estimates, subject to bounded updates and reprojection checks. These projections
are pose-derived observations; this stage does not extract new image correspondences. Candidates
without an accepted pose update retain their original estimate. Geometric agreement contributes
to confidence ranking, and symmetry-aware pose NMS removes duplicate hypotheses.

The selected IPD configuration disables the CAD-box segmentation feedback pass and uses this
cross-view stage after per-view registration. Thus the pipeline supports different compositions
under a common interface; the two-pass T-LESS configuration is not assumed for every dataset.
Pretrained network weights remain fixed in all of these configurations.

\section{Experimental Evaluation}
\label{sec:results}
We evaluate the pipeline across eight BOP datasets: HOPE, HOPEv2, T-LESS, XYZ-IBD, IPD,
HB, YCB-V, and LM-O. These cover household and industrial objects, measured and predicted
depth, and both localization and detection. The evaluation combines previously recorded
leaderboard results and application-oriented measurements of detection coverage and pose error.
These measurements answer different questions and are reported with their dataset split and
processing stage. Pretrained network
weights remain fixed; prompts, CAD appearance, inference budgets, and selection settings can
vary by configuration.

\subsection{Benchmarks, inputs, and outputs}
\label{sec:datasets}
Table~\ref{tab:benchmarks} summarizes the benchmarks and configuration-development data.
\emph{Multi-view RGB} is used for T-LESS, YCB-V, and IPD, with FoundationStereo predicting
depth from calibrated views. The current FoundationPose implementation is limited to
single-view RGB-D pose estimation. For IPD, an additional cross-view stage
(Section~\ref{sec:stage4}) consolidates the per-view estimates and ranks candidates by
geometric consistency, aiming to improve robustness under occlusion.

\emph{Single-view RGB-D} is used for HOPE, HOPEv2, XYZ-IBD, HB, LM-O, and a separate IPD
submission, using measured sensor depth. XYZ-IBD and this IPD configuration pair depth with
grayscale images.

For each evaluated image, the pipeline produces instance masks, object-to-camera 6-DoF poses,
and candidate scores. Localization uses the supplied target identities and instance counts;
detection searches the configured object catalogue without supplied instance counts.

\begin{table}[htbp]
\centering
\caption{Benchmarks, input settings, and data used to develop configurations. Network weights
are not fine-tuned. Localization supplies target identities and instance counts; detection does not.}
\label{tab:benchmarks}
\small
\begin{tabularx}{\textwidth}{l X l l X}
\toprule
Dataset & Principal difficulty & Task & Our input & Configuration developed on \\
\midrule
HOPE~\citep{tyree2022hope} & 28 toy grocery items; 21 share geometry with another item and
  differ in printed labels & Localization & Single RGB-D & One validation scene; checked on
  nine held-out scenes \\
HOPEv2 & HOPE objects; all 28 classes searched without supplied counts & Detection &
  Single RGB-D & As HOPE \\
T-LESS~\citep{hodan2017tless} & Texture-less, often near-identical industrial parts &
  Localization & Multi-view RGB & Public test annotations \\
XYZ-IBD~\citep{bopDatasets} & Bins of touching, identical, reflective parts & Detection &
  Single RGB-D & Validation, one frame per object \\
IPD~\citep{kalra2024ipd} & Small parts, dark scenes, and incomplete sensor depth & Detection &
  Both & Labeled validation; scene-disjoint checks for later variants \\
HB~\citep{bopDatasets} & Varied objects in clutter and occlusion & Localization &
  Single RGB-D & Custom PrimeSense validation subset; inherited validation prompts \\
YCB-V~\citep{bopDatasets} & Household objects with occlusion and appearance ambiguity &
  Localization & Multi-view RGB & Saved test scenes, split by scene for later tuning/checking \\
LM-O~\citep{bopDatasets} & Occluded objects in a cluttered scene & Localization &
  Single RGB-D & Inherited test-tuned prompts; later tuning/checking within the same scene \\
\bottomrule
\end{tabularx}
\end{table}

\subsection{Metrics}
\label{sec:metrics}
BOP-19 localization uses average recall (AR), averaged over visible surface discrepancy (VSD),
maximum symmetry-aware surface distance (MSSD), and maximum symmetry-aware projection distance
(MSPD). BOP-24 detection uses average precision (AP), averaged over diameter-normalized MSSD
and MSPD~\citep{hodan2020bop,bopTasks}. We report these scores on a 0--1 scale; VSD is not a
component of the detection AP reported here.

For our target application of robotic manipulation, we prioritize reliable object detection
and millimetre-scale pose accuracy, particularly for minimally occluded objects with at least
90\% visibility. More heavily occluded objects receive lower priority for immediate
manipulation because limited physical access can make grasping difficult or require moving
other objects first.

The reported aggregate diagnostics measure selected-mask precision and recall at IoU~$\geq 0.5$ against
rendered, occlusion-aware ground-truth masks, excluding instances with less than 10\% visible
silhouette. Visibility is computed by jointly rendering annotated CAD models; occlusion by
unannotated clutter is not represented and can therefore cause visibility to be overestimated.
Pose errors are measured only for mask-matched predictions with a valid pose.
Alongside ADD/ADD-S, we report the median and 90th percentile (P90) of
maximum-vertex error, in millimetres, and the fraction within 5\,mm. For asymmetric objects,
this is the largest corresponding-vertex displacement; for objects declaring symmetry, the
evaluator uses the bidirectional nearest-neighbour maximum. This custom measure is distinct
from BOP MSSD. Misses and unmatched detections do not enter its error distribution, so pose
percentiles must be interpreted together with precision, recall, and the number of matches.

For failure analysis, we decompose translation error into optical-axis and lateral components
and examine the 10\% of matched poses with the largest maximum-vertex errors.

\subsection{BOP leaderboard results}
\label{sec:leaderboard}
\begin{figure}[!htbp]
\centering
\includegraphics[width=\textwidth]{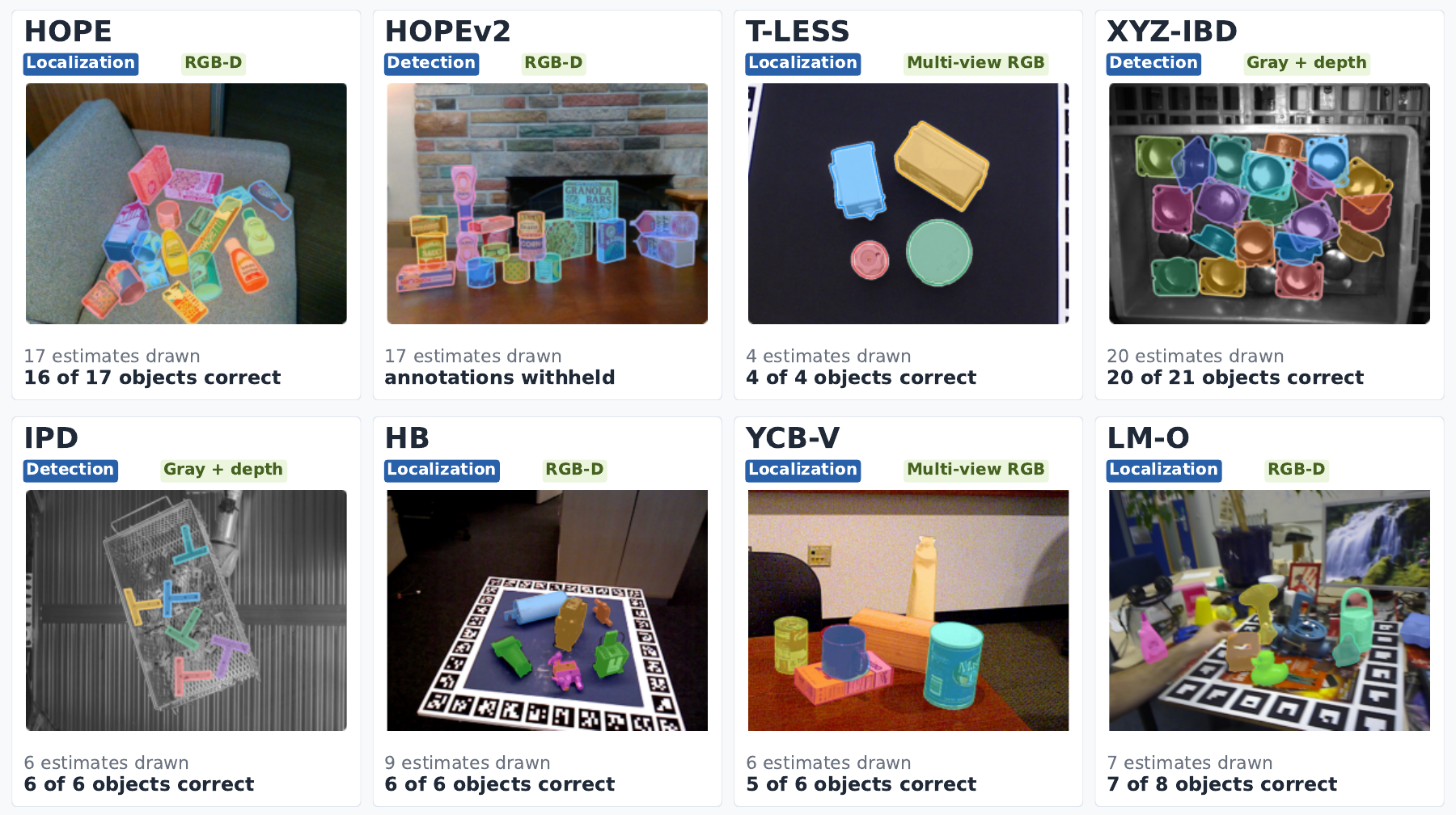}
\caption{\textbf{Predicted CAD poses across eight benchmarks.} Coloured regions show CAD models
at estimated poses. HOPE and T-LESS display the top-ranked estimates using supplied instance
counts; HOPEv2, XYZ-IBD, and IPD display positive-score detections after overlap suppression
(single-view RGB-D for IPD). HB, YCB-V, and LM-O show the per-view selected estimates from
Table~\ref{tab:applicationmetrics}, using frames with median pose error near each dataset's
overall median. An object is \emph{correct} when ADD/ADD-S is within 10\% of its diameter;
the last three panels additionally require mask IoU~$\geq0.5$ and use the eligible ground-truth
instances as denominators. The first five images are HOPE validation scene~2, HOPEv2 test
scene~3, T-LESS test scene~1, XYZ-IBD validation scene~30, and IPD validation scene~0.
The IPD image is brightened for display. These examples illustrate pose outputs rather than
5\,mm manipulation success.}
\label{fig:benchmark-examples}
\end{figure}

Table~\ref{tab:bopresults} summarizes official BOP test-set results~\citep{bopLeaderboards}.
Application-oriented measurements are reported separately in
Section~\ref{sec:applicationmetrics}. Figure~\ref{fig:benchmark-examples} organizes qualitative examples
across all eight benchmarks.

\begin{table}[htbp]
\centering
\caption{Official BOP test-set results by input setting.
Scores are AR for localization and AP for detection, with rank in parentheses. \emph{Best other
entry} is the highest-scoring entry that is not ours, with its input. Dashes denote input
settings without a reported submission.}
\label{tab:bopresults}
\small
\begin{threeparttable}
\begin{tabular}{l l c c l}
\toprule
& & \multicolumn{2}{c}{Ours} & \\
\cmidrule(lr){3-4}
Dataset & Task (metric) & Multi-view RGB & Single-view RGB-D & Best other entry \\
\midrule
HOPE\tnote{a} & Localization (AR) & -- & \textbf{0.853} (1) & 0.666 (RGB-D) \\
HOPEv2 & Detection (AP) & -- & \textbf{0.668} (1) & 0.599 (RGB-D) \\
T-LESS\tnote{b} & Localization (AR) & 0.803 (7) & -- & 0.834 (RGB-D) \\
XYZ-IBD & Detection (AP) & -- & 0.765 (4) & 0.816 (multi-view RGB) \\
IPD & Detection (AP) & 0.701 (6) & 0.696 (7) & 0.984 (multi-view RGB) \\
HB & Localization (AR) & -- & 0.795 (35) & 0.910 (RGB-D) \\
YCB-V & Localization (AR) & 0.531 (92) & -- & 0.918 (RGB-D) \\
LM-O & Localization (AR) & -- & 0.721 (26) & 0.796 (RGB-D) \\
\bottomrule
\end{tabular}
\begin{tablenotes}
\footnotesize
\item[a] Seen-object leaderboard, where methods may train on the target objects; ours does not.
\item[b] Tuned using public test annotations, so not a blind evaluation.
\item Entry names: SAM-FP (HOPE; IPD single-view), SAM-FP (CyclicFP) (HOPEv2, XYZ-IBD),
SAM3-FS-FP (T-LESS, YCB-V), SAM-FP (depth-aware ranking) (HB, LM-O), and
SAM3-FS-FP (cross-view matching) (IPD multi-view).
\item Scores and ranks for HB, YCB-V, and LM-O were verified on 6~October~2026;
the other rows retain the September~2026 snapshot.
\end{tablenotes}
\end{threeparttable}
\end{table}

In the September snapshot, the measured-depth configurations rank first on HOPE and HOPEv2, exceeding
the next entries by 0.187 AR and 0.069 AP. XYZ-IBD reaches AP~0.765 from a single view,
compared with 0.816 for the leading multi-view entry. Without a depth sensor, T-LESS reaches
AR~0.803, compared with 0.834 for the leading RGB-D entry. These comparisons involve different
sensing conditions and do not isolate model quality.

IPD's multi-view RGB and single-view RGB-D submissions reach AP~0.701 and 0.696, respectively.
The multi-view configuration scores higher on MSPD (0.763 versus 0.721) and lower on MSSD
(0.638 versus 0.671). The leading entry in the snapshot reaches AP~0.984 with multiple views.

The additional unseen-object localization submissions achieve AR~0.795 on HB (rank~35)
and 0.721 on LM-O (rank~26) using measured depth. On YCB-V, the multi-view RGB configuration
achieves AR~0.531 (rank~92)~\citep{bopHB2026,bopLMO2026,bopYCBV2026}.
These official test-set scores complement the application-oriented measurements below,
which use the stated splits and evaluate per-view selection before submission postprocessing.

\subsection{Application-oriented accuracy}
\label{sec:applicationmetrics}
Table~\ref{tab:applicationmetrics} summarizes the best available application-oriented results
for each dataset. Where multiple comparable runs are available, we select the configuration
with the highest mask F1 score, $2PR/(P+R)$, and report all metrics from that same run.
Metrics evaluate per-view selection, before export ranking and, for IPD, before cross-view
fusion; these configurations can differ from the leaderboard submissions. T-LESS covers
all 1,000 images and 4,904 image--object targets in the official BOP-19 test list.
HOPE covers all 50 public validation images. Its localization diagnostics restrict predictions
to the supplied target identities. XYZ-IBD covers all 750 validation images across 15 scenes,
searching all 15 object classes in every image using grayscale images and registered sensor depth.

\begin{table}[htbp]
\centering
\caption{Application-oriented results, with one configuration per
dataset. Results use the full public HOPE and XYZ-IBD validation splits,
the full T-LESS BOP-19 test list, HB and IPD validation data,
a YCB-V test subset, and LM-O test images. Precision and recall use selected-mask
IoU~$\geq0.5$. Maximum-vertex errors are in
millimetres over $N$ matched poses; the last column gives the percentage within 5\,mm.
The selection criterion is mask F1, so individual pose-error measures need not be optimal.}
\label{tab:applicationmetrics}
\small
\setlength{\tabcolsep}{4pt}
\begin{threeparttable}
\begin{tabular}{l r r r r r r}
\toprule
& & & & \multicolumn{2}{c}{Max-vertex error (mm)} & \\
\cmidrule(lr){5-6}
Dataset & $N$ & Prec. (\%) & Recall (\%) & Median & P90 & $\leq5$\,mm (\%) \\
\midrule
HOPE\tnote{a} & 865 & 68.22 & 94.02 & 3.57 & 8.14 & 73.87 \\
T-LESS\tnote{b} & 5,190 & 61.85 & 79.15 & 3.41 & 7.43 & 77.98 \\
XYZ-IBD & 13,020 & 75.73 & 65.26 & 2.45 & 8.34 & 82.40 \\
IPD & 682 & 70.24 & 60.57 & 7.06 & 77.96 & 34.75 \\
HB & 525 & 80.40 & 77.78 & 4.51 & 8.19 & 60.95 \\
YCB-V & 3,759 & 73.79 & 92.40 & 12.29 & 26.69 & 5.69 \\
LM-O & 1,116 & 86.65 & 77.29 & 10.28 & 17.07 & 4.93 \\
\bottomrule
\end{tabular}
\begin{tablenotes}
\footnotesize
\item[a] HOPE and HOPEv2 share a public validation split but have different test sets;
HOPEv2 adds seven test scenes~\cite{bopDatasets}. This row evaluates only the 50 validation
images and is reported once, under HOPE.
\item[b] Uses public test annotations for configuration development; not a blind evaluation.
\end{tablenotes}
\end{threeparttable}
\end{table}
\FloatBarrier

\paragraph{HOPE: shared geometry and class ambiguity.}
Many HOPE objects share geometry and differ mainly in printed appearance, making class
identification difficult when labels are hidden. With a fixed zero cutoff on the
FoundationPose-based ranking score, the pipeline achieves 68.22\% precision and 94.02\% recall,
with 73.87\% of the 865 matched poses within 5\,mm. The median error is 3.57\,mm, while
P90 is 8.14\,mm. Thus, high detection recall is accompanied by residual pose errors that
exceed the manipulation tolerance for a substantial fraction of matched objects.

\paragraph{T-LESS: accurate matches with residual ambiguity.}
Across the full benchmark target list, 77.98\% of 5,190 matched poses satisfy the 5\,mm
tolerance. However, 3,201 unmatched selected proposals limit precision to 61.85\%.
Texture-less, geometrically similar parts challenge class identification and candidate
selection. The median maximum-vertex error is 3.41\,mm and P90 is 7.43\,mm, showing that
accurate typical poses still leave a gap to a consistent 5\,mm tolerance. The median
translation error is 1.57\,mm; maximum-vertex error additionally captures orientation error.

\paragraph{XYZ-IBD: typical accuracy and failures on elongated parts.}
Touching, repeated parts challenge instance separation and pose registration. With a fixed
zero cutoff on the FoundationPose-based ranking score, 82.40\% of matched poses are within
5\,mm, but recall is 65.26\%. The cutoff retains 13,020 of the 17,908 true mask matches
available with permissive selection. On these same ground-truth instances, median error is
2.45\,mm in both settings, indicating that improved aggregate pose statistics largely reflect
which instances are retained. P90 is 8.34\,mm. The highest-error 10\% of matched poses have
a median translation error of 12.25\,mm; LongRod accounts for 394 of the 1,302 matches in
this group. These observations identify position error and elongated-part registration as
remaining limitations despite the low overall median.

\paragraph{IPD: candidate rejection and concentrated pose failures.}
Selection retains 682 of the 1,015 true mask matches available before filtering, explaining
the reduction in recall to 60.57\%. On the same 682 ground-truth instances matched before
and after configuration changes, median pose error remains unchanged, consistent with a
strong selection effect in the aggregate improvement. P90 remains high at 77.96\,mm,
compared with a 7.06\,mm median. The highest-error 10\% have a median translation error
of 36.30\,mm, indicating substantial position errors among the less accurate estimates.
These measurements precede cross-view consolidation.

\paragraph{HB: mask overlap and pose accuracy.}
HB achieves a median maximum-vertex error of 4.51\,mm and P90 of 8.19\,mm, with 60.95\%
of matched poses within 5\,mm. Only 6.67\% of matched poses have translation error above
5\,mm, showing the additional sensitivity of maximum-vertex error to orientation. The
median mask IoU within the highest-error 10\% is 0.93, so accurate segmentation alone
does not ensure the required pose accuracy in cluttered scenes.

\paragraph{YCB-V: appearance and pose registration.}
Restoring CAD textures and increasing the final pose-search budget reduces P90 from 134.17
to 26.52\,mm on the same 3,743 matched ground-truth instances. This supports the importance
of appearance and registration settings, although the combined change does not isolate their
individual effects. The current median translation error remains 8.60\,mm; 65.71\% of
matched poses have an absolute camera-depth translation error above 5\,mm, compared with
16.07\% exceeding 5\,mm laterally. Residual depth-direction offsets therefore remain
an important limitation. The full matched set has P90 of 26.69\,mm and only 5.69\% within
5\,mm despite 92.40\% recall.

\paragraph{LM-O: residual error despite accurate masks.}
Occlusion complicates detection, but even the 188 matched poses with mask IoU~$\geq0.9$
have a median maximum-vertex error of 8.68\,mm, with only 13.83\% within 5\,mm.
High mask overlap is therefore insufficient for the desired pose tolerance. Translation
error exceeds 5\,mm for 66.85\% of matched poses, and all 112 poses in the worst 10\%
exceed that translation tolerance. P90 is 17.07\,mm, with only 4.93\% of all matched poses
within 5\,mm. Sensor depth, CAD alignment, and pose refinement remain possible contributors
to the residual offsets.

\paragraph{Visibility and manipulation tolerances.}
Among matched poses with at least 90\% rendered visibility, the fraction within 5\,mm is
85.84\% for XYZ-IBD ($N=7{,}947$), 81.24\% on HOPE validation matches ($N=501$),
79.08\% for T-LESS ($N=3{,}914$),
65.78\% for HB ($N=412$), 34.33\% for IPD ($N=670$), 5.90\% for YCB-V ($N=2{,}440$),
and 5.07\% for LM-O ($N=888$). High rendered visibility alone does not ensure millimetre
accuracy. These subsets use the visibility model defined in Section~\ref{sec:metrics}
and remain conditional on successful mask matching.

For manipulation, detection coverage and absolute pose tolerances must therefore be
considered together. Across the available evaluations, 4.93--82.40\%
of matched poses satisfy the 5\,mm maximum-vertex threshold. These perception metrics do
not directly measure grasp success.

\FloatBarrier

\section{Robot Demonstration: From Camera Calibration to Grasping}
\label{sec:robot}
\begin{figure}[t]
  \centering
  \includegraphics[width=\textwidth]{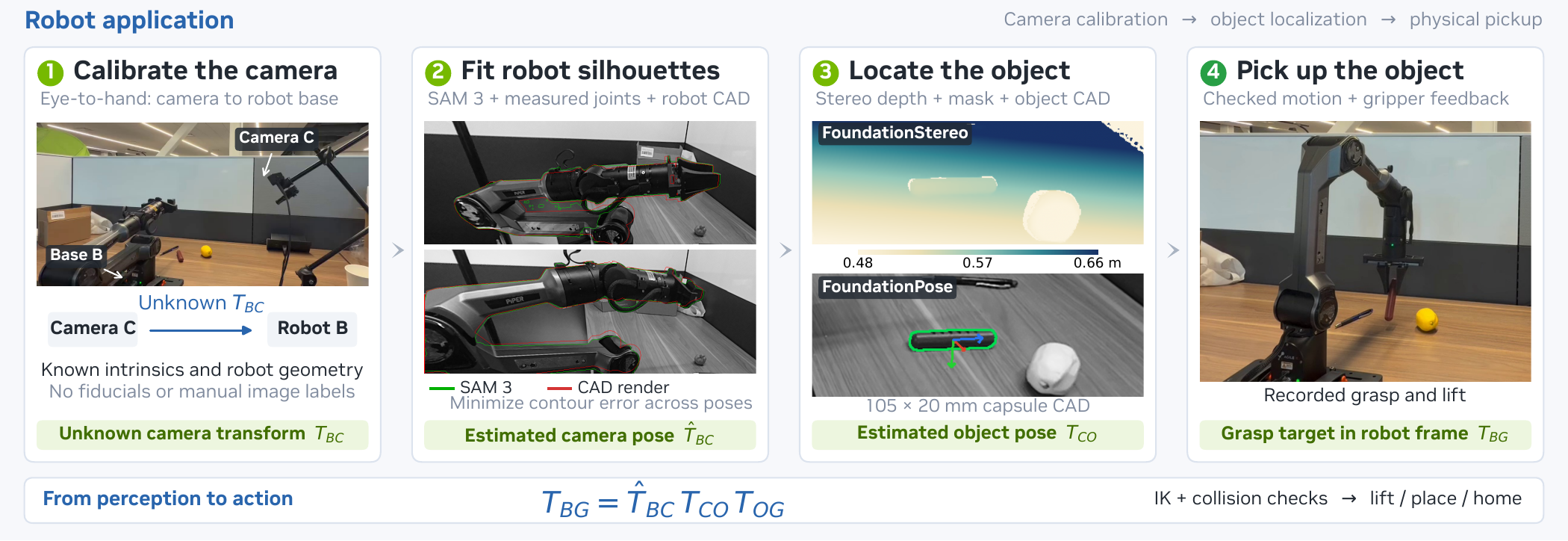}
  \caption{\textbf{From an unknown camera extrinsic to physical pickup.}
  (1)~The external camera's transform to the robot base is unknown.
  (2)~SAM~3 contours (green) are matched to CAD renders (red) across measured
  robot configurations to estimate $T_{BC}$.
  (3)~FoundationStereo depth and a SAM~3 proposal support FoundationPose
  registration; the overlay shows the observed mask and estimated object axes.
  (4)~The composed transform supplies a grasp target for checked motion.
  Phone frames in (1,4) are from a separate recorded demonstration;
  camera outputs in (2,3) are from the latest calibration/pickup attempt.
  The panels illustrate the procedure, not synchronized views of one trial.}
  \label{fig:robot-pipeline}
\end{figure}

We integrate \ours{} with an AgileX Piper arm, a parallel gripper, and an external
Luxonis OAK stereo camera to pick up a tabletop sausage, approximated by a
105\,$\times$\,20\,mm capsule CAD model (\cref{fig:robot-pipeline}).
The eye-to-hand calibration problem is to recover $T_{BC}\in SE(3)$, which maps
the reference camera frame $C$ into the robot base frame $B$. We assume known
rectified intrinsics $K$, stereo calibration, joint feedback, and robot geometry.
The camera may be relocated between runs but remains fixed during each run.

\paragraph{Calibration using the robot silhouette.}
We move through bounded joint configurations near home and retain stationary
images paired with encoder measurements $q_i$. SAM~3 produces arm masks $M_i$;
training-image consistency identifies stationary foreground to exclude from
contour matching. A broad image/CAD search initializes the camera transform
without a previous camera pose. Native-resolution refinement minimizes
\begin{equation}
 \hat T_{BC}=\arg\min_{T\in SE(3)}\sum_i
 D_{\rho}\!\left(\partial M_i,\,
 \partial\mathcal{R}(\mathcal{M}_{\mathrm{robot}}(q_i),K,T^{-1})\right),
 \label{eq:robotcalibration}
\end{equation}
where $\mathcal{R}$ renders the posed robot CAD and $D_{\rho}$ is a symmetric
nearest-contour distance with a Cauchy penalty,
equal weighting across poses and matching directions, and stationary regions
omitted. Three initializations and unused validation poses check consistency
before manipulation. No fiducial board or manual image annotation is required;
calibrated optics and accurate robot geometry remain necessary.

\paragraph{Perception and execution.}
With the same camera session open, a fresh stereo observation is processed by
FoundationStereo, SAM~3, and FoundationPose to obtain object-to-camera pose
$T_{CO}$. A model-defined
grasp transform $T_{OG}$ gives
\begin{equation}
 T_{BG}=\hat T_{BC}T_{CO}T_{OG}.
 \label{eq:robotchain}
\end{equation}
The planner compares the capsule's two end-equivalent grasp orientations,
solves inverse kinematics, and checks sampled robot meshes for self-collision
and table clearance. Table mounting height and a tuned tool clearance are
explicit setup parameters. Joint-feedback and gripper guards supervise
approach, closure, a 90\,mm lift, placement, and return home.

\paragraph{Observed outcomes and scope.}
A logged completed run took 375.9\,s including calibration and perception,
with 126.4\,s for manipulation. In the latest fresh attempt, the maximum
pairwise camera-estimate discrepancy was 3.16\,mm and $0.30^{\circ}$; two
held-out contour residuals were 4.95 and 2.31 pixels at width 640.
The arm lifted the object, but a gripper-aperture guard stopped lowering;
recovery returned it home before shutdown. Pickup is therefore distinguished
from a completed placement cycle. These are feasibility demonstrations,
not a controlled success-rate study: estimator agreement and contour residuals
do not establish absolute calibration accuracy, and silhouette fitting does
not resolve all occlusion, geometry, symmetry, or grasp-retention failures.
\FloatBarrier

\section{Conclusion}
\label{sec:conclusion}
We presented SAM-FoundationX, a configurable perception pipeline that combines pretrained
segmentation, stereo, and pose estimation for CAD-based object localization. Its application
focus is the integration of these components through consistent metric geometry, optional
pose-guided re-segmentation, and candidate selection. The same registration interface supports
calibrated RGB views and measured-depth input while keeping network weights fixed.

Evaluation covers HOPE, HOPEv2, T-LESS, XYZ-IBD, IPD, HB, YCB-V, and LM-O. The application-oriented
measurements show that detection coverage and pose accuracy vary across datasets, and candidate
selection affects both recall and the distribution of retained pose errors. These measurements
should be interpreted with their data splits and task protocols. Future work includes more
extensive comparisons under matched sensing conditions,
confidence estimation for downstream decisions, reduced inference cost, and physical-robot
studies connecting localization error to manipulation success.

\section*{Broader Impact}
The intended applications include robotic handling of household objects and industrial parts.
Errors in pose or object identity can propagate into incorrect robot actions, so deployment
requires task-specific validation and independent motion constraints. Use of the released
pipeline also remains subject to the licences of its pretrained models and evaluation datasets;
benchmark pose accuracy alone does not establish safe operation around people.

\clearpage
\bibliographystyle{plainnat}
\bibliography{main}

\end{document}